\documentclass[10pt,letterpaper,twocolumn]{article}
\newif\ifanon
\anonfalse            %

\usepackage[letterpaper,textwidth=6.75in,textheight=9in,top=1in,columnsep=0.25in,headheight=12pt,headsep=0.2in,hmarginratio=1:1]{geometry}
\usepackage{times}
\usepackage[T1]{fontenc}
\usepackage[utf8]{inputenc}
\usepackage{microtype}
\usepackage{graphicx}
\usepackage{amsmath,amssymb,amsthm}
\usepackage{booktabs}
\usepackage{makecell}
\usepackage[table]{xcolor}
\usepackage[font=small,labelfont=bf,skip=4pt]{caption}
\usepackage{algorithm}
\usepackage{algpseudocode}
\usepackage{enumitem}
\usepackage{fancyhdr}
\usepackage{titlesec}
\usepackage{natbib}
\setcitestyle{authoryear,round,citesep={;},aysep={,},yysep={;}}   % ICML citation style
\usepackage[hidelinks]{hyperref}
\hypersetup{pdftitle={Splice Editor: Co-Designing Inference and Training for Agents That Write Code in Edits},pdfauthor={Sachit Kuhar}}

\makeatletter\def\NAT@spacechar{~}\makeatother
\ifdefined\pdfsuppresswarningpagegroup\pdfsuppresswarningpagegroup=1\fi

\titleformat{\section}{\large\bfseries\raggedright}{\thesection.}{0.6em}{}
\titlespacing*{\section}{0pt}{1.6ex plus 0.5ex minus 0.3ex}{0.9ex plus 0.2ex}
\titleformat{\subsection}{\normalsize\bfseries\raggedright}{\thesubsection.}{0.5em}{}
\titlespacing*{\subsection}{0pt}{1.3ex plus 0.4ex minus 0.3ex}{0.6ex plus 0.2ex}
\titlespacing*{\paragraph}{0pt}{0.9ex plus 0.3ex minus 0.2ex}{0.6em}

\fancypagestyle{firstpage}{\fancyhf{}\fancyfoot[C]{\small\thepage}}

\definecolor{rowhl}{HTML}{EEF3FD}
\newcommand{\gr}[1]{\textcolor{black!45}{#1}}
\newcommand{\x}{\ensuremath{\times}}
\newcommand{\ours}{Splice Editor}
\newcommand{\figfile}[2]{\IfFileExists{#2}{\includegraphics[width=#1]{#2}}{\fbox{\parbox[c][3cm][c]{#1}{\centering\small missing: \texttt{\detokenize{#2}}}}}}

\newtheorem{proposition}{Proposition}
\algrenewcommand\algorithmicrequire{\textbf{Input:}}
\algtext*{EndIf}
\algtext*{EndFor}
\algtext*{EndWhile}

\renewenvironment{abstract}{\begin{center}\fontsize{11}{13}\selectfont\bfseries Abstract\end{center}\vspace{-0.6ex}\begin{quote}}{\end{quote}\vspace{0.4ex}}

\begin{document}

\twocolumn[{%
  \vspace*{0.05in}
  \hrule height 1pt
  \vspace{0.16in}
  \begin{center}
    {\Large\bfseries Splice Editor: Co-Designing Inference and Training for Agents That Write Code in Edits\par}
  \end{center}
  \vspace{0.10in}
  \hrule height 1pt
  \vspace{0.14in}
  \begin{center}
    \ifanon\textbf{Anonymous Authors}\else\textbf{Sachit Kuhar}\fi
  \end{center}
  \vspace{0.10in}
  \captionsetup{type=figure}
  \begin{center}
    \figfile{\textwidth}{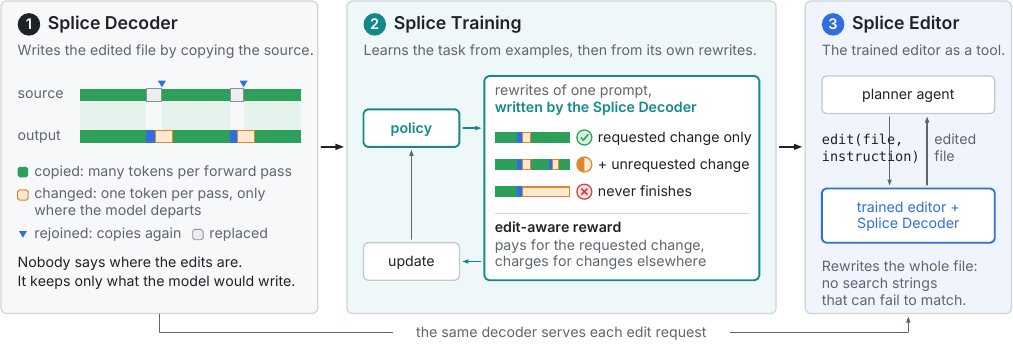}
  \end{center}
  \vspace{-0.6ex}
  \caption{\textbf{Splice Editor uses the source file twice: the decoder copies it, and training charges for changing it where nobody asked.} (1)~The \emph{Splice Decoder} copies unchanged code from the source many tokens per forward pass, writes token by token only where the model departs from it, and resumes copying once the output rejoins the source. (2)~\emph{Splice Training} learns the editing task from reference edits, then improves on its own rewrites, generated by the decoder and scored by a reward that pays for the requested change and charges for changes elsewhere. (3)~Behind an agent's edit tool, the trained editor rewrites whole files through the same decoder; the agent finishes its tasks 3.4\x{} sooner than with the untrained model.}
  \label{fig:overview}
  \vspace{1.2ex}
}]

\thispagestyle{firstpage}
{\let\thefootnote\relax\footnotetext{\raggedright Preprint. Correspondence to: Sachit Kuhar \textless kuhar.sachit@gmail.com\textgreater.}}

\begin{abstract}
Long-horizon coding agents spend much of a run writing files, and every edit is two jobs: change what was asked, and reproduce the rest of the file exactly. Targeted edits skip the second job but break when their search strings fail to match; a whole-file rewrite is robust but pays one sequential forward pass per reproduced token. We present \ours{}, which gives the second job to the source file, at inference and in training. The \emph{Splice Decoder} copies unchanged code many tokens per forward pass, writes token by token only where the model departs from the source, and resumes copying when the output rejoins it, without being told where the edits are; because it preserves the output distribution, it serves edit requests and generates RL rollouts alike. \emph{Splice Training} teaches the editing task from reference edits, then trains the model on its own rewrites, generated by the decoder, with a reward that pays for the requested change and charges for any other change. The \emph{Splice Editor} serves the trained model through the decoder as an agent's edit tool. The Splice Decoder makes off-the-shelf editors up to 3.9\x{} faster with the same outputs and generates RL rollouts 4.4\x{} faster than standard decoding. Splice Training raises accuracy on held-out edits from 16\% (untrained) to 41\% and makes the editor cheaper to decode, with far fewer outputs that never finish. Behind an agent's edit tool, the Splice Editor keeps the resolve rate on SWE-bench Verified, and the agent finishes its tasks 3.4\x{} sooner than with the untrained model behind the same tool.
\end{abstract}

\section{Introduction}
\label{sec:intro}

\begin{figure*}[t]
  \centering
  \figfile{0.74\textwidth}{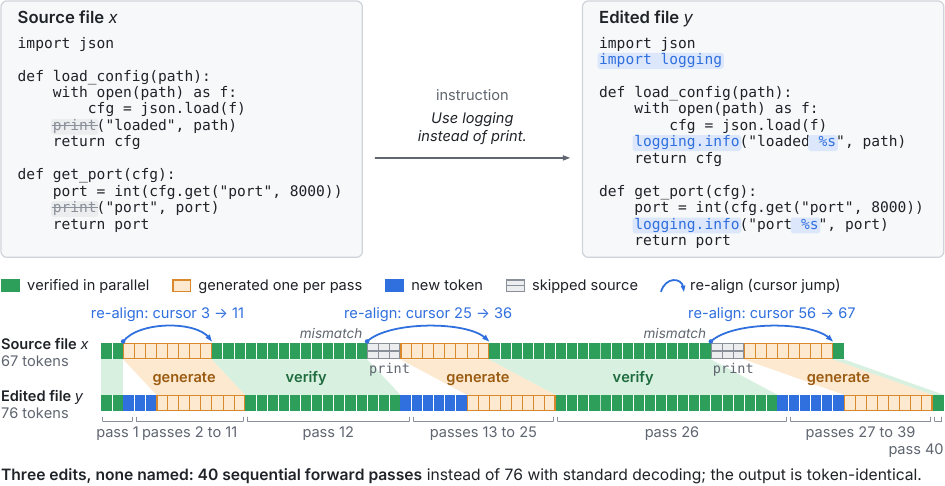}
  \caption{\textbf{The Splice Decoder turns one instruction into any number of edits in one decoding call, without being told where they are or how many are needed.} The source file $x$ is its own draft: the decoder copies unchanged code many tokens per forward pass and decodes one token per pass only around the edits. Here the instruction implies three edits but names none of them. The decoder keeps a \emph{cursor}, the position in $x$ it will copy next, and finds each edit where the model stops agreeing with $x$. Read the trace left to right: it is one loop, run once per edit. (1)~\emph{Verify in parallel:} one forward pass checks a long run of source tokens at the cursor and keeps every token the model would have written itself (\textcolor[HTML]{227744}{green}). (2)~\emph{Mismatch:} where the model disagrees with the source, the same pass supplies the model's own token. (3)~\emph{Generate:} the model writes one token per pass (\textcolor[HTML]{965900}{amber}; new tokens \textcolor[HTML]{285AB0}{blue}). (4)~\emph{Re-align:} as soon as the last $k_0 = 8$ generated tokens also appear in the source at or after the cursor, the cursor jumps past them (\textcolor[HTML]{285AB0}{arrows}), skipping the replaced source (\textcolor[HTML]{5F6670}{gray}), and step~1 resumes. In this worked example, the instruction requires 40 sequential forward passes instead of 76 with standard decoding, a 1.9\x{} saving.}
  \label{fig:main}
\end{figure*}

Long-horizon coding agents spend much of a run reading and writing files. Code is rarely written in one left-to-right pass \citep{fried2023incoder}: an agent opens a file, changes a few spans, and leaves the rest untouched. It can write such a change in two ways. Targeted edits, such as search-and-replace blocks, are short but must match the file exactly, so a single whitespace mismatch makes the edit fail \citep{zhang2026sweedit}. Rewriting the whole file avoids matching errors but is costly for long files \citep{zhang2026sweedit}: under standard decoding, every unchanged token takes its own sequential forward pass. Over a long run these failures and costs add up, and how the edit interface is designed changes how many issues an agent resolves \citep{yang2024sweagent}. This paper makes the robust option cheap: a whole-file rewrite whose sequential cost depends mainly on the edit, not on the length of the file.

Speculative decoding \citep{stern2018blockwise,leviathan2023fast} cuts sequential passes by letting a cheap drafter guess the next few tokens, which the model verifies in one pass. Drafts come from smaller models or extra heads \citep{leviathan2023fast,cai2024medusa,li2024eagle}, retrieval datastores \citep{he2024rest}, or previously seen text \citep{oliaro2025suffix,dumitru2025copyspec}. An edit inverts the problem: the draft needs no guessing, because the source file is already correct everywhere except at the edits; the hard part is knowing where the output is in the file after each change. Drafters that copy from the input do not track this. N-gram lookup and its ranked variant PLD+, used for input-guided tasks including code editing \citep{somasundaram2025pld}, choose their match afresh at each step, anywhere in the text, so in repeated code they can draft from the wrong copy; aggressive decoding resumes at a unique match, under greedy decoding only \citep{sun2021instantaneous}. None shares the verification of the input across the many rollouts that RL draws for one prompt. On the training side, edit training makes editors more accurate \citep{aggarwal2025nextcoder,wei2025swerl}, and PRepair finds that penalizing large edits raises prompt-lookup acceptance \citep{ke2026prepair}: training can shape decoding cost, yet each of these methods trains for a decoder it takes as given.

We present \ours{}, built on a view of editing as two jobs: change what was asked, and reproduce the rest of the file exactly. The source file can do most of the second job, at inference and in training (Figure~\ref{fig:overview}). At inference, the \emph{Splice Decoder} treats the rest of the source as the draft. It keeps a \emph{cursor}, the position in the source it will copy next, and one forward pass verifies a long run of the source there. Its distinctive step comes after a mismatch: the decoder writes one token per pass while watching for the output to rejoin the source at or after the cursor, then jumps there and resumes verifying long runs (Figure~\ref{fig:main}). Nobody tells it where the edits are or how many there are. Verification uses the speculative sampling rule \citep{leviathan2023fast}, so the decoder preserves the output distribution, and it needs no draft model and no training of its own.

Editing is how a coding agent acts on code, so the editor must also be accurate. \emph{Splice Training} follows what each stage of learning leaves to fix. Supervised fine-tuning on whole-file edits teaches the task: the editor learns what a requested change looks like and changes far less code that nobody asked about. The fine-tuned editor can often write the right edit but does not do so reliably, so we then train it on its own rewrites with on-policy RL, here GRPO \citep{shao2024deepseekmath}, and a reward that puts exact edits first and charges for changes nobody asked for (\S\ref{sec:policy}). That charge serves both sides: an unrequested change is wrong for the agent and slow for the decoder, which writes it one token per pass. These rewrites come from the \emph{batched Splice Decoder}: all rollouts of a prompt rewrite the same source file, so it scores that file in one pass shared by all of them, then lets each rollout copy and depart on its own; because it preserves the output distribution, the rollouts remain samples of the policy.

The \emph{Splice Editor} puts the two together behind an \emph{edit tool}: a planner agent delegates each edit to the trained editor, which rewrites the whole file with the Splice Decoder, so the unchanged code is always there to copy. Delegating edits pays off on its own, as SWE-Edit cuts an agent's inference cost by 17.9\% by splitting its edit interface into a viewer and an editor subagent \citep{zhang2026sweedit}.

\paragraph{Contributions.}
\begin{itemize}[leftmargin=*,itemsep=1pt,topsep=2pt]
\item \textbf{\ours{}, a co-designed stack for code editing} (\S\ref{sec:method}--\S\ref{sec:editor}): the Splice Decoder, which copies the source from a cursor, finds the edits without being told where or how many they are, and shares one pass over the source among all rollouts of a prompt; Splice Training, which teaches the editing task by supervised fine-tuning, then trains the editor on its own rewrites, generated by the decoder, with an edit-aware reward; and an edit tool that serves the result to an agent. We prove that the decoder keeps the model's output distribution and never needs more sequential passes than standard decoding.
\item \textbf{One decoder for serving and RL} (\S\ref{sec:res-vllm}, \S\ref{sec:res-offshelf}): in vLLM, the Splice Decoder serves single edit requests 19\x{} faster on repetitive files and generates RL rollouts 4.4\x{} faster than standard decoding. On off-the-shelf editors it is up to 3.9\x{} faster with the same outputs.
\item \textbf{A more accurate editor, and an agent that finishes sooner} (\S\ref{sec:res-policy}, \S\ref{sec:agent}): Splice Training raises held-out accuracy from 16\% for the untrained model to 41\%, and the editor is cheaper to decode, with far fewer outputs that never finish. Behind the edit tool, the agent hands more of its edits to the Splice Editor, keeps its resolve rate, and finishes its tasks 3.4\x{} sooner than with the untrained editor.
\end{itemize}

\section{The Splice Decoder}
\label{sec:method}

Panel~1 of Figure~\ref{fig:overview} shows the Splice Decoder at a glance; this section makes it precise. Given a source file and an instruction, the decoder writes the whole edited file, copying the unchanged code from the source, for a single edit request or for the rollouts that RL draws for one prompt. Section~\ref{sec:policy} trains the editor on these rollouts, and Section~\ref{sec:editor} serves it to an agent.

\paragraph{Problem formulation.} A request has a prompt $c$, which contains a source file followed by an instruction; the file's tokens are $x = (x_1, \dots, x_n)$, ending with the closing code fence and the end-of-turn token. The model writes the whole edited file after $c$, and the decoder drafts it from $x$, so the first verification pass scores the sequence $x \,\|\, \text{instruction} \,\|\, x$: the file, the instruction, and the file again as the draft. We draw $G \ge 1$ samples $y^{(1)}, \dots, y^{(G)}$ of the edited file: $G = 1$ serves a request, and $G > 1$ are the rollouts that RL draws for one prompt. For a sample $y$ at output position $t$, $p_t(\cdot) = p(\cdot \mid c, y_{<t})$ is the model's next-token distribution. We write $x_{a:b}$ for $(x_a, \dots, x_b)$. Each sample keeps a \emph{cursor} $j$, the next source position to copy, and is in one of two modes, copying or editing. Nobody supplies the cursor, the edit locations or the number of edits; the decoder finds them.

\paragraph{Copy step.} The draft is the rest of the source from the cursor, $d = x_{j:n}$. One forward pass on $y$ followed by $d$ yields the model's distribution at every draft position: $d_i$ would sit at position $t = |y| + i$. Under greedy decoding, the longest prefix of $d$ that matches the argmax is kept. Under sampling, each draft token is accepted with the model's own probability for it, and at the first rejection a replacement is sampled with the rejected token removed:
\begin{equation}
\Pr[\text{accept } d_i] = p_t(d_i), \qquad z \sim \frac{p_t(v)\,\mathbf{1}[v \neq d_i]}{1 - p_t(d_i)} .
\label{eq:accept}
\end{equation}
This is the speculative sampling rule \citep{leviathan2023fast} with a one-hot draft; BubbleSpec uses the same one-hot form for its drafts \citep{xu2026bubblespec}. The accepted tokens are appended to $y$, the cursor moves past them to the first rejected position $j_0$, and the token $z$ there comes from the same pass. Conceptually, each draft runs to the end of the file. vLLM, however, limits how many draft tokens a sequence can propose in one step; we call this limit $K$, so in vLLM each draft is the next $K$ source tokens.

\begin{figure}[t]
\centering\figfile{\columnwidth}{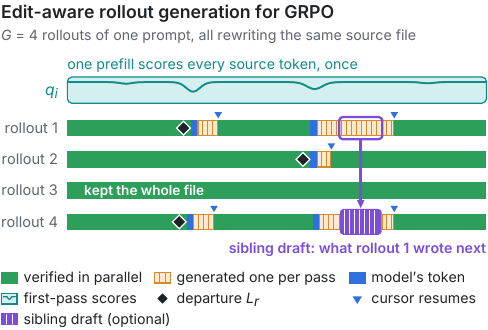}
\caption{\textbf{Splice Training generates its rollouts with the batched Splice Decoder.} All rollouts of a prompt rewrite the same source file, so one prefill scores it once for the whole group (\textcolor[HTML]{0F6F6F}{$q_i$}). Each rollout keeps the source up to its own departure point (diamond), then runs the loop of Figure~\ref{fig:main} with its own cursor, and may draft from what a sibling already wrote (\textcolor[HTML]{64478D}{purple}). Drafts change only what is proposed, never what is kept, so the rollouts remain independent samples of the policy.}
\label{fig:eight}
\end{figure}

\paragraph{Shared first pass.} The first copy step drafts the whole source, and it is the same computation for every sample of the prompt. Since this draft is longer than $K$, we run it as one prefill of $c$ followed by $x$, which computes $q_i = p(x_i \mid c, x_{<i})$ for $i = 1, \dots, n$ once for the whole group (Figure~\ref{fig:eight}). Sample $r$ draws its own uniforms $\xi^{(r)}_i$ and keeps the source up to its first rejection,
\begin{equation}
L_r = \min\bigl\{ i : \xi^{(r)}_i \ge q_i \bigr\} - 1, \qquad \min \emptyset = n + 1,
\label{eq:departure}
\end{equation}
which applies Eq.~\ref{eq:accept} to all $n$ positions at once. If $L_r = n$, the sample is the source itself. Otherwise its next token $z_r$ is drawn from the residual at position $L_r + 1$ (Eq.~\ref{eq:accept}), and its recorded log-probability is corrected by adding \mbox{$\log(1 - q_{L_r+1})$}, so that RL sees the policy's own log-probabilities. Whether to run the first pass is a hyperparameter. Any RL method that samples several rollouts per prompt, such as GRPO, can share it; we turn it on for rollouts and off for single requests (\S\ref{sec:res-vllm}).

\paragraph{Edit step and re-alignment.} After a mismatch, the sample decodes one token per pass, $y_t \sim p_t$, as in standard decoding, and collects the tokens written since the mismatch in a buffer $b$, starting with $z$. After each new token, the decoder asks whether the output has rejoined the source: whether the last $k_0$ tokens of $b$ equal the $k_0$ source tokens just before some position $j' \ge \ell$, where the bound $\ell$ equals $j_0$ unless the floor keeps it lower. It resumes copying at the nearest such position,
\begin{equation}
j^\star = \min\bigl\{ j' \ge \ell : x_{j'-k_0:j'-1} = b_{|b|-k_0+1:|b|} \bigr\},
\label{eq:realign}
\end{equation}
and sets $j \leftarrow j^\star$. The source tokens between the edit's start and the matched $k_0$ tokens are the ones the edit replaced. Replacements, insertions and deletions all follow from this rule; no stop token marks the end of an edit, so one call makes any number of edits.

\paragraph{Re-alignment floor.} Repetitive code can contain the same $k_0$ tokens in several places after the cursor, so Eq.~\ref{eq:realign} can jump too far ahead. On its own, such a jump cannot be undone: later searches start at or after it, so the source it skipped is written one token per pass. The floor treats each jump as tentative until the following copy steps accept $C$ source tokens. If a mismatch comes first, the bound $\ell$ in Eq.~\ref{eq:realign} stays at the end of the last confirmed copy run, so the next re-alignment can move the cursor back. $C$ is a hyperparameter; $C = 0$ trusts every jump at once and switches the floor off.

\paragraph{Drafts inside edits.} Inside an edit the cursor has no draft to offer, so by default the sample writes one token per pass. Another drafter can fill the gap, and which one is a hyperparameter: none, n-gram lookup in the sample's own context, or, in a group, a sibling: if another sample has already written the last tokens this one wrote, it proposes what that sample wrote next, as in grouped speculative decoding for RL \citep{qin2026seer}. Such drafts change only how many tokens are proposed, never which are kept.

\begin{algorithm}[t]
\caption{The Splice Decoder for $G$ samples of one prompt ($G = 1$: one request; $G > 1$: rollouts of one prompt). Each iteration is one batched forward pass. Items marked $\dagger$ apply only to groups.}
\label{alg:splice}
\small
\begin{algorithmic}[1]
\Require prompt $c$, source $x_1, \dots, x_n$, model $p$, $G$, $k_0$, draft cap $K$, floor $C$
\If{first pass on} \Comment{a hyperparameter}
  \State $q_i \gets p(x_i \mid c, x_{<i})$ for $i \le n$ \Comment{one prefill}
  \For{$r = 1, \dots, G$}
    \State $L_r \gets$ Eq.~\ref{eq:departure} with $r$'s uniforms; $y^{(r)} \gets x_{1:L_r}$
    \If{$L_r < n$}
      \State append $z_r \sim$ residual at $L_r{+}1$ \Comment{log-prob.\ fix}
      \State $j_r, \ell_r \gets L_r + 1$; $b_r \gets (z_r)$; $u_r \gets 0$; edit mode
    \EndIf
  \EndFor
\Else
  \State for each $r$: $j_r, \ell_r \gets 1$; $u_r \gets 0$; copy mode
\EndIf
\While{some $y^{(r)}$ is unfinished} \Comment{one forward pass}
  \For{each unfinished $r$}
    \If{copy mode} $d_r \gets x_{j_r:\min(n,\, j_r + K - 1)}$ \Comment{rest of file, cut to $K$}
    \Else{} $d_r \gets$ sibling text$^\dagger$, n-gram draft, or none
    \EndIf
  \EndFor
  \State verify all $d_r$ in one batched pass (Eq.~\ref{eq:accept})
  \For{each unfinished $r$ and each token $y_t$ it keeps}
    \If{copy mode and $y_t = x_{j_r}$}
      \State $j_r \gets j_r + 1$; $u_r \gets u_r + 1$
    \ElsIf{copy mode}
      \State edit mode; $b_r \gets (y_t)$
      \State \textbf{if} $u_r \ge C$ \textbf{then} $\ell_r \gets j_r$ \Comment{$C = 0$: no floor}
    \Else
      \State append $y_t$ to $b_r$
      \State \textbf{if} $|b_r| \ge k_0$ and Eq.~\ref{eq:realign} gives $j^\star$ \textbf{then}
      \State \quad $j_r \gets j^\star$; $u_r \gets 0$; copy mode
    \EndIf
  \EndFor
\EndWhile
\State \Return $y^{(1)}, \dots, y^{(G)}$ with their log-probabilities$^\dagger$
\end{algorithmic}
\end{algorithm}

\paragraph{Preserving the output distribution.} Drafts only decide which tokens are proposed; the model decides which are kept. The hyperparameters ($k_0$, $K$, $C$, the first pass and the source of edit drafts) therefore change the speed, never the distribution of the output.

\begin{proposition}[Distribution preservation]
\label{prop:exact}
For any setting of the hyperparameters, greedy decoding with the Splice Decoder returns the greedy output of $p$ for every sample, and sampling returns $G$ independent samples of $p(y \mid c)$ whose recorded log-probabilities are the policy's.
\end{proposition}

\noindent\emph{Why.} Each draft token is fixed before the model scores its position, and for such a token the acceptance rule of Eq.~\ref{eq:accept} emits every token $v$ with probability exactly $p_t(v)$. So every output token is drawn from the model's own next-token distribution, as in standard decoding, and the samples stay independent because each draws its own random numbers. The first pass is the same rule on all $n$ positions at once; adding $\log(1 - q_{L_r+1})$ restores the policy's log-probability of the replacement token. Appendix~\ref{app:proofs} gives the proof and an equivalent coupled implementation.

\paragraph{Cost.} A sample waits for sequential forward passes. Let the output have $n'$ tokens and $N$ edits, where edit $e$ writes $m_e$ new tokens.

\begin{proposition}[Cost]
\label{prop:cost}
The Splice Decoder never uses more than $n'$ sequential forward passes for a sample. If edits decode one token per pass (no drafts inside edits) and each edit re-aligns exactly $k_0$ tokens after its last new token, it uses $S = V + \sum_{e=1}^{N} (m_e + k_0 - 1)$ passes, where $V$ is the number of copy steps.
\end{proposition}

\noindent Every pass commits at least one token, and each edit decodes its $m_e$ new tokens and $k_0$ re-alignment tokens, the first of them from the preceding copy step. If accepted draft tokens make up a share $\rho$ of the output, $S \ge (1 - \rho)\,n'$, because each pass commits at most one token that was not drafted, so the speedup in passes is at most $1/(1 - \rho)$, the \emph{copy limit}; wall-clock speedups are lower, because a pass that verifies many tokens takes longer than a one-token pass.

\section{Splice Training}
\label{sec:policy}

Splice Training (Figure~\ref{fig:overview}, panel~2) teaches the task from reference edits, then lets the editor learn from its own rewrites under a reward that states what a good edit is.

\paragraph{Learning the task from reference edits.} A general instruction model knows code but has not learned to edit: to change what was asked and reproduce everything else. We fine-tune it on whole-file edits from real commits, each with instructions in several styles, from a terse request to a planner's step, since an editor behind a tool must follow whatever the planner writes. This gives the \emph{SFT start}.

\paragraph{Learning from its own rewrites.} Fine-tuning shows the editor only reference edits, which are correct and always finish; it never sees its own mistakes, such as a rewrite that changes a line too many or never closes. We posit that the editor improves by learning from exactly these rewrites. Splice Training therefore continues with on-policy RL, here GRPO \citep{shao2024deepseekmath}, which samples several rewrites of each request and moves probability toward the better ones. A group of rewrites carries a signal only when its members differ, so training favors requests whose rewrites disagree. The rewrites come from the batched Splice Decoder introduced in Section~\ref{sec:intro} (Figure~\ref{fig:eight}): one pass over the shared source serves the whole group, and each rollout then copies and departs on its own. Exactness matters more here than at serving time. GRPO credits every rollout as if the policy had written it, so a decoder that shifted the output distribution would bias the update itself, not just the output; the batched decoder preserves the distribution (Proposition~\ref{prop:exact}) and records the policy's own log-probabilities, so the RL objective is unchanged.

\paragraph{Edit-aware reward.} For an edit, close is not correct: one wrong token can break the program, so a reward that pays for similarity alone pays for near-misses as if they were partly right. The reward therefore puts exact edits first, gives smaller credit to close ones, and charges for changes nobody asked for:
\begin{equation}
R(y) = \begin{cases}
-1 & \text{invalid,}\\
1 - \lambda h & y \equiv_{\mathrm{AST}} y^{\star},\\
\alpha \max(0, s) - \lambda h & \text{otherwise,}
\end{cases}
\label{eq:reward}
\end{equation}
where an invalid output does not parse or lacks its closing fence, $y^{\star}$ is the reference edited file, $\equiv_{\mathrm{AST}}$ means equal abstract syntax trees, $s$ is the similarity between the output's changed lines and the reference's, adapted from SWE-RL \citep{wei2025swerl}, and $h$ counts the output's hunks that lie away from every reference hunk, up to a cap. Because every output is a whole file, the reward compares syntax trees rather than text and needs no tests. Its two credit tiers serve two kinds of group. When some rewrites of a request are exact, credit given to a near-miss is credit taken from them; the weights $\alpha < 1$ and $\lambda > 0$ keep every correct output above every incorrect one. When none is exact, near-miss credit is the only signal; we scale advantages by their spread over the whole batch rather than within each group, so this credit stays small instead of being stretched to full size. The charge for unrequested hunks matters twice: such a change is wrong for the planner and slow for the decoder, which must write it rather than copy it. So does the penalty for an output that never closes, which is both invalid and the decoder's most expensive case, since it leaves the source and never rejoins it.

\section{The Splice Editor}
\label{sec:editor}

\paragraph{Edit tool.} The Splice Editor serves the trained editor through the Splice Decoder as a tool that a frontier agent calls (Figure~\ref{fig:overview}, panel~3): a planner agent delegates a file edit with one call to \texttt{edit(file, instruction)}. The editor reads the whole file and writes the whole edited file; the tool writes it back and returns the diff, and the planner can always edit files itself. This builds on SWE-Edit, which delegates edits from the agent to an editor subagent and shows that the split lowers the agent's inference cost \citep{zhang2026sweedit}. Serving our editor in that role lets us measure what Splice Training and the Splice Decoder change for a long-horizon coding agent on SWE-bench-style tasks (\S\ref{sec:agent}).

\paragraph{Each part makes the others cheaper.} The tool always hands the editor a whole file to copy; the decoder makes both serving and RL rollouts cheap without changing what the policy learns; and the reward teaches the editor to leave unrequested code alone, which the decoder copies fastest.

\section{Experiments}
\label{sec:results}

\paragraph{Setup.} We evaluate each layer in turn: the Splice Decoder (\S\ref{sec:res-vllm}, \S\ref{sec:res-offshelf}), Splice Training (\S\ref{sec:res-policy}) and the Splice Editor behind an agent (\S\ref{sec:agent}). We implement the Splice Decoder twice: on Hugging Face Transformers \citep{wolf2020transformers} for the off-the-shelf editors (\S\ref{sec:res-offshelf}), and as a drafter inside vLLM \citep{kwon2023vllm} for single requests and GRPO groups (\S\ref{sec:res-vllm}), which accepts drafts without probabilities by exactly the rule of Eq.~\ref{eq:accept}. Splice Training starts from Qwen2.5-Coder-1.5B-Instruct.

\subsection{In vLLM, the Splice Decoder speeds up both RL rollouts and edit requests}
\label{sec:res-vllm}

\begin{table}[t]
\caption{\textbf{Built up one component at a time, the Splice Decoder speeds up both rollouts and single requests.} Speedup over standard decoding on GRPO rollouts ($G = 8$) and on single edit requests ($G = 1$). Gray: n-gram+, vLLM's n-gram drafter with our settings for edits. Shaded: fastest in each column. Italics: estimated, not timed.}
\label{tab:buildup}
\centering\small\setlength{\tabcolsep}{3pt}
\begin{tabular}{@{}lccc@{}}
\toprule
& Rollouts & \multicolumn{2}{c}{Single requests ($G=1$)} \\
\cmidrule(l){3-4}
Method & ($G=8$) & Repetitive & Constructed \\
\midrule
Standard decoding & 1.00\x & 1.0\x & 1.0\x \\
vLLM n-gram, standard & 0.95\x & 2.0\x & 2.4\x \\
\gr{vLLM n-gram+ (ours)} & \gr{3.54\x} & \gr{17.9\x} & \gr{27.1\x} \\
\addlinespace[2pt]
Splice Decoder: cursor & \emph{0.57\x} & 1.6\x & 2.2\x \\
\quad + re-alignment floor & \emph{2.34\x} & 9.5\x & 24.4\x \\
\quad + n-gram drafts in edits & 3.67\x & 19.2\x & \cellcolor{rowhl}34.2\x \\
\quad + shared first pass & \cellcolor{rowhl}4.39\x & \cellcolor{rowhl}19.6\x & 32.0\x \\
\bottomrule
\end{tabular}
\end{table}

\paragraph{Workloads and baselines.} We build the decoder up one component at a time on the two workloads it serves: GRPO rollouts of the trained editor, eight per prompt ($G = 8$), and single edit requests ($G = 1$). We compare it with standard decoding and with vLLM's n-gram drafter in its standard setting. We also apply our view of an edit to that drafter: the output copies long runs of the source, so a drafter should propose long runs from long matches. With its draft and match lengths tuned this way on editing prompts, by the same protocol as the Splice Decoder's, we call it \emph{n-gram+} (gray in Table~\ref{tab:buildup}). Appendix~\ref{app:timing} describes the prompt sets and how they are timed.

\paragraph{Each component adds speed on top of the cursor.} Table~\ref{tab:buildup} starts from the cursor alone, which drafts the rest of the source from the position it will copy next, and adds the other components one at a time. On rollouts, the cursor alone is slower than standard decoding: without the floor, a jump to the wrong copy cannot be undone, and every pass pays for draft tokens that are then rejected. The floor makes jumps safe, n-gram drafts inside edits speed up the edits themselves, and the shared first pass verifies the common source file once per group; with all four, rollouts run 4.4\x{} faster than standard decoding. Single requests follow the same pattern, from 1.6\x{} with the cursor alone to 19.2\x{} on repetitive files and 34.2\x{} on constructed ones; there the first pass changes little, because no group shares it.

\paragraph{The Splice Decoder still outperforms n-gram+.} vLLM's n-gram drafter gives no speedup in its standard setting (0.95\x{}), but n-gram+ reaches 3.5\x{}, so our view of edits transfers to it. The full Splice Decoder is still 1.23\x{} faster than n-gram+ per rollout round. On single requests, the decoder is 1.02\x{}, 1.07\x{} and 1.22\x{} faster per request than n-gram+ on typical, repetitive and constructed requests.

\begin{table}[t]
\caption{\textbf{The speedup depends on the type of file.} The full Splice Decoder against n-gram+ on three types of file, four edits each. Speedup: Splice over n-gram+. Correct: share of outputs that make the requested edit (\%), n-gram+ / Splice, over 12 single requests or 96 rollouts per type.}
\label{tab:fresh}
\centering\footnotesize\setlength{\tabcolsep}{1.6pt}
\begin{tabular}{@{}lcccccc@{}}
\toprule
& \multicolumn{2}{c}{Ordinary (real)} & \multicolumn{2}{c}{Repetitive (real)} & \multicolumn{2}{c}{Constructed (synth.)} \\
\cmidrule(lr){2-3}\cmidrule(lr){4-5}\cmidrule(l){6-7}
& Speedup & Correct & Speedup & Correct & Speedup & Correct \\
\midrule
Single requests & 1.10\x & 75 / 75 & 2.57\x & 0 / 0 & 1.15\x & 100 / 100 \\
Rollouts & 1.11\x & 75 / 76 & 3.64\x & 0 / 3 & 1.36\x & 100 / 100 \\
\bottomrule
\end{tabular}
\end{table}

\paragraph{The speedup depends on the file.} Table~\ref{tab:fresh} ablates the type of file being edited, on a separate set of edits from outside the training data. \emph{Ordinary} files are real files from public repositories with little repeated code; \emph{repetitive} files are real files in which much of the code repeats; \emph{constructed} files are synthetic, highly repetitive registries in which the requested edit changes a single number. The decoder is faster than n-gram+ on every type, and most on repetitive ones, where a match found anywhere in the text can point to the wrong copy while the cursor keeps the draft in place. The two methods are equally correct, since they write nearly the same outputs.

\subsection{With the Splice Decoder, off-the-shelf editors keep their outputs and run faster}
\label{sec:res-offshelf}

\begin{table}[t]
\caption{\textbf{The Splice Decoder gives the same outputs 2.4--3.9\x{} faster on off-the-shelf code editors.} Outputs are token-identical to standard decoding, so pass@1 is unchanged; speedup is in wall-clock time on files the model changed. Indented rows are the models that each edit-trained model started from. $^\dagger$Instruct model.}
\label{tab:offshelf}
\centering
\small
\setlength{\tabcolsep}{3pt}
\begin{tabular}{@{}llcc@{}}
\toprule
Model & Edit training & pass@1 & Speedup \\
\midrule
Osmosis-Apply-1.7B & RL (apply) & 92.3 & 3.37\x \\
\quad Qwen3-1.7B & none & 65.4 & 3.25\x \\
\addlinespace[2pt]
FastApply-1.5B & SFT (apply) & 85.6 & 3.34\x \\
\quad Qwen2.5-Coder-1.5B$^\dagger$ & none & 64.4 & 3.16\x \\
\addlinespace[2pt]
NextCoder-7B & SFT & 47.1 & 3.41\x \\
\quad Qwen2.5-Coder-7B$^\dagger$ & none & 47.6 & 3.49\x \\
\addlinespace[2pt]
EditCoder-6.7B & SFT & 44.2 & 3.94\x \\
\quad DeepSeek-Coder-6.7B & none & 35.6 & 2.44\x \\
\bottomrule
\end{tabular}
\end{table}

\begin{figure}[t]
  \centering
  \figfile{\columnwidth}{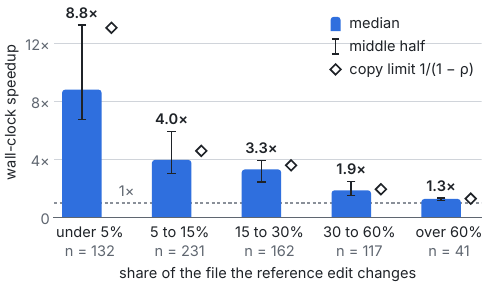}
  \caption{\textbf{The smaller the edit, the larger the speedup.} Median speedup over standard decoding on the correct outputs of Table~\ref{tab:offshelf}, grouped by how much of the file the edit changes: small edits leave long runs of source to verify in parallel. Diamonds mark the copy limit $1/(1-\rho)$ for a copied share $\rho$; whiskers span the middle half.}
  \label{fig:share}
\end{figure}

\paragraph{Models and data.} We run the Splice Decoder on eight models: four edit-trained ones (Osmosis-Apply-1.7B, FastApply-1.5B, NextCoder-7B \citep{aggarwal2025nextcoder}, EditCoder-6.7B \citep{cassano2024canitedit}) and the four models they were trained from. The apply models and their base models take CanItEdit-Apply, a variant we build in which each problem comes with an update snippet built from the reference diff; the others take CanItEdit's descriptive and lazy instructions \citep{cassano2024canitedit}. Decoding is greedy and in fp32.

\paragraph{Same outputs, faster.} Outputs match standard decoding token for token in all 1,260 runs, so accuracy is unchanged, and files the models changed decode 2.4\x{} to 3.9\x{} faster (Table~\ref{tab:offshelf}).

\paragraph{Smaller edits gain more.} The speedup is set mainly by the share of the file the edit changes (Figure~\ref{fig:share}): it falls from a median of 8.8\x{} when the edit changes under 5\% of the file to 1.3\x{} above 60\%, close to the copy limit above 5\%. CanItEdit's files are short (median 32 lines); agent edits change a smaller share of larger files, and on 84 merged edits from an earlier agent run, the median edit decodes 29.1\x{} faster than with standard decoding.

\subsection{Splice Training improves the editor}
\label{sec:res-policy}

\begin{table*}[t]
\caption{\textbf{Splice Training makes the editor more accurate and cheaper to decode.} Pass@1 on held-out repositories and two outside benchmarks at two sampling temperatures, and tokens committed per forward pass under the Splice Decoder (higher is cheaper). Splice Training improves on its SFT start in every column and scores above matched SFT, a control trained on the reference edits of the same prompts. The highlighted row is Splice Training; every editor is decoded with the Splice Decoder. Parentheses: change from the SFT start.}
\label{tab:policy}
\centering
\small
\setlength{\tabcolsep}{3.2pt}
\begin{tabular}{@{}l ccc ccc cc@{}}
\toprule
& \multicolumn{3}{c}{pass@1, $T = 0.6$} & \multicolumn{3}{c}{pass@1, $T = 1$} & \multicolumn{2}{c}{Decoding efficiency} \\
\cmidrule(lr){2-4}\cmidrule(lr){5-7}\cmidrule(l){8-9}
Editor & Held-out & PR-Edit & CanItEdit & Held-out & PR-Edit & CanItEdit & \makecell{tokens/pass $\uparrow$\\($T=0.6$)} & \makecell{tokens/pass $\uparrow$\\($T=1$)} \\
\midrule
SFT start & 35.4 & 27.5 & 18.8 & 28.7 & 22.0 & 15.8 & 30.17 & 19.16 \\
Matched SFT & 39.4 {\footnotesize(+4.0)} & 26.3 {\footnotesize($-$1.2)} & 16.4 {\footnotesize($-$2.4)} & 32.8 {\footnotesize(+4.1)} & 22.7 {\footnotesize(+0.7)} & 13.0 {\footnotesize($-$2.8)} & 29.88 {\footnotesize(0.99\x)} & 20.17 {\footnotesize(1.05\x)} \\
\rowcolor{rowhl} Splice Training (SFT+RL) & \textbf{40.7} {\footnotesize(+5.3)} & \textbf{30.1} {\footnotesize(+2.6)} & \textbf{20.8} {\footnotesize(+2.0)} & \textbf{38.0} {\footnotesize(+9.3)} & \textbf{28.3} {\footnotesize(+6.3)} & \textbf{17.8} {\footnotesize(+2.0)} & \textbf{32.88} {\footnotesize(1.09\x)} & \textbf{30.34} {\footnotesize(1.58\x)} \\
\bottomrule
\end{tabular}
\end{table*}

\paragraph{Editors and benchmarks.} Training edits come from real commits to permissively licensed Python libraries outside SWE-bench Verified, split by repository and decontaminated against the evaluation sets. We compare the SFT start; Splice Training (SFT+RL), which continues it with GRPO under Eq.~\ref{eq:reward} on a request pool re-screened during training (Appendix~\ref{app:rl-eval}); and \emph{matched SFT}, a data-matched control that fine-tunes on the SFT start's data plus the reference edits of the records that supply RL's prompts. We evaluate on three benchmarks: \emph{held-out repositories}, 737 edits from libraries never seen in training; \emph{PR-Edit}, 221 Python tasks from the benchmark released with SWE-Edit \citep{zhang2026sweedit}; and \emph{CanItEdit}, 208 items with hidden tests \citep{cassano2024canitedit}. We sample at $T = 1$, the temperature of RL rollouts, and at a moderate $T = 0.6$. Appendix~\ref{app:rl-eval} gives the scoring, the intervals and what each training stage changes.

\paragraph{Splice Training makes the editor more accurate.} Splice Training improves on its SFT start on every benchmark at both temperatures (Table~\ref{tab:policy}), including PR-Edit and CanItEdit, whose instructions and programs differ from the training data. On held-out repositories at $T = 1$, pass@1 rises by 9.3 points (28.7 $\to$ 38.0).

\paragraph{Extra reference edits do not close the gap.} Matched SFT trains on the reference edits of the same prompts. It comes close to Splice Training on held-out repositories at $T = 0.6$, but trails it on both outside benchmarks, and the gap grows with temperature (Table~\ref{tab:policy}): Splice Training loses less accuracy as sampling becomes more random. This agrees with work finding that RL generalizes beyond SFT on the same prompts \citep{chu2025sft}.

\paragraph{Splice Training also makes the editor cheaper to decode.} This is where the co-design pays off: the reward penalizes outputs that never finish and charges for unrequested changes, and the Splice Decoder verifies copied text in parallel, so the trained editor decodes faster. At $T = 1$, the Splice Decoder commits 30.3 tokens per forward pass for Splice Training against 19.2 for its SFT start (1.58\x{}; Table~\ref{tab:policy}). Matched SFT stays close to its start, so the gain comes from Splice Training, not from the extra data.

\begin{figure}[tb]
  \centering
  \figfile{\columnwidth}{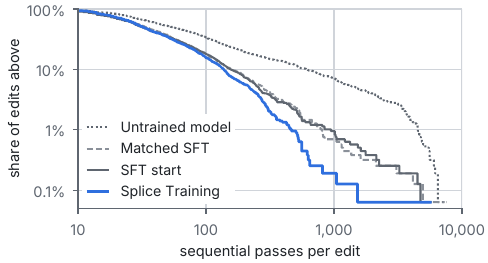}
  \caption{\textbf{Splice Training cuts the long tail of decoding work.} Share of held-out edits still unfinished after a given number of sequential forward passes (log scales). The trained editors need similar passes for a typical edit, but Splice Training produces far fewer runaways that run to the length limit.}
  \label{fig:decodetail}
\end{figure}

\paragraph{The saving comes from the tail.} Figure~\ref{fig:decodetail} plots, for held-out edits under greedy decoding, the share still unfinished after each number of forward passes. On a typical edit the trained editors need about the same number of passes; they differ in the tail. The SFT start and matched SFT produce runaway outputs that never close and run to the length limit. Though few, these take about a quarter of their passes; Splice Training produces a quarter as many or fewer (Appendix~\ref{app:rl-eval}). Section~\ref{sec:agent} finds the same pattern in agent runs. We hypothesize that penalizing unfinished outputs removes runaways. The reward gives $-1$ to an output that lacks its closing fence (Equation~\ref{eq:reward}), as every runaway does, so GRPO learns to avoid them; SFT on reference edits sees only outputs that finish and gets no such signal. This agrees with PRepair, which found that the reward's shape moves decoding cost: GRPO without an edit penalty lowered prompt-lookup throughput, and an edit-penalized variant raised it \citep{ke2026prepair}.

\subsection{Behind an agent, the Splice Editor keeps accuracy and saves time}
\label{sec:agent}

\begin{table}[t]
\caption{\textbf{Behind an agent's edit tool, the Splice Editor keeps the resolve rate, takes on the most edits and gives the shortest run.} A planner agent solves SWE-bench Verified tasks either editing files itself (None) or delegating edits to our editors. The highlighted row is the Splice Editor. Assigned: edits delegated; Merged: share applied; Own: edits the planner made itself; Run: wall-clock time of the 100-task run; Decode: the editor's total GPU decode time; Longest: slowest single edit. $^*$Native tools. $^\ddagger$Partial log.}
\label{tab:agent}
\centering
\footnotesize
\setlength{\tabcolsep}{2.1pt}
\begin{tabular}{@{}lccccccc@{}}
\toprule
Editor & \makecell{Re-\\solved} & \makecell{As-\\signed} & \makecell{Merged\\(\%)} & Own & \makecell{Run\\(min)} & \makecell{Decode\\(min)} & \makecell{Longest\\(s)} \\
\midrule
None$^*$ & 83 & 0 & n/a & 146 & 33.4 & n/a & n/a \\
Untrained model & 79 & 97 & 72\rlap{$^\ddagger$} & 134 & 79.4 & $\ge$57.1\rlap{$^\ddagger$} & 414\rlap{$^\ddagger$} \\
SFT start & 80 & 106 & 69 & 100 & 25.0 & 10.9 & 133 \\
Matched SFT & 78 & 107 & 74 & 103 & 14.0 & 10.7 & 58 \\
\rowcolor{rowhl} Splice Editor & 83 & 111 & 76 & 95 & 11.8 & 11.1 & 32 \\
\bottomrule
\end{tabular}
\end{table}

\paragraph{Agent and tasks.} As in Figure~\ref{fig:overview}~(3), the planner delegates a file edit with one call to \texttt{edit(file, instruction)}, and the Splice Editor rewrites the whole file and returns the diff (Section~\ref{sec:editor}). Our planner is Claude Haiku 5.5 in mini-SWE-agent, from the SWE-agent project \citep{yang2024sweagent}. It solves a fixed 100-task subset of SWE-bench Verified \citep{jimenez2024swebench}, either editing files itself or with one of our 1.5B editors behind the tool: the Splice Editor or, as controls behind the same tool and decoder, the untrained model, the SFT start or matched SFT. Each editor decodes greedily with the Splice Decoder.

\paragraph{The agent stays as accurate.} With any of our editors behind the tool, the planner resolves about as many tasks as when it edits files itself: 78 to 83, against 83 (Table~\ref{tab:agent}). Delegating edits to a 1.5B editor leaves the agent's accuracy about the same, whichever editor serves them.

\paragraph{A better editor takes on more of the work.} The planner assigns more edits to a better editor and makes fewer itself: it assigns 111 edits to the Splice Editor against 97 to the untrained model, and its own edits fall from 134 to 95. More of the Splice Editor's edits merge than any other editor's.

\paragraph{Tasks finish sooner.} With the Splice Editor, the agent finishes a task 3.4\x{} sooner on average than with the untrained model behind the same tool, and the whole run takes 11.8 minutes instead of 79.4 (Table~\ref{tab:agent}). The agents share one editor server, so a slow edit holds up every agent queued behind it: the untrained model's outputs sometimes run on for minutes, and it decodes for at least 57 minutes in total. Delegating edits also lowers cost: SWE-Edit finds that splitting the edit interface into a viewer and an editor subagent cuts inference cost on SWE-bench Verified by 17.9\% \citep{zhang2026sweedit}, and the Splice Editor builds on this design.

\paragraph{The Splice Editor has the shortest tail.} Its slowest edit takes 32\,s, 4\x{} shorter than the SFT start's, and none of its outputs reached the length limit, against one each for the SFT models. This is the tail of Section~\ref{sec:res-policy}, seen inside an agent run.

\section{Related Work}
\label{sec:related}

\begin{figure}[t]
  \centering
  \figfile{\columnwidth}{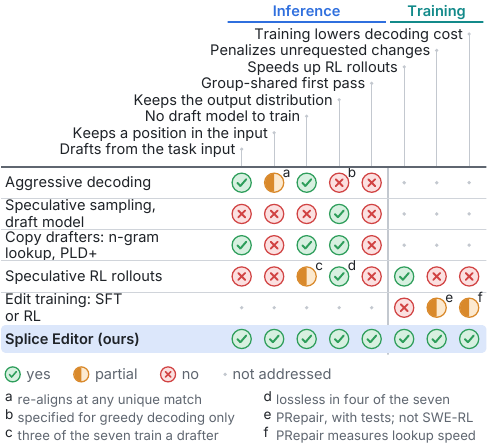}
  \caption{\textbf{Prior work addresses inference or training; the Splice Editor addresses both.} A dot marks a side a family does not address; edit training is NextCoder, SWE-RL and PRepair \citep{aggarwal2025nextcoder,wei2025swerl,ke2026prepair}. Letters mark partial cases.}
  \label{fig:matrix}
\end{figure}

\paragraph{Inference: the input as the draft.} Blockwise parallel decoding \citep{stern2018blockwise} and speculative sampling \citep{leviathan2023fast} verify drafted tokens in one pass, the latter without changing the output distribution, and BASS runs speculative decoding for many sequences at once \citep{qian2024bass}. Drafts come from smaller models \citep{leviathan2023fast} or extra heads \citep{cai2024medusa,li2024eagle}, token trees from small models \citep{miao2024specinfer}, retrieval \citep{he2024rest}, suffix trees over prompts and outputs \citep{oliaro2025suffix}, copied spans \citep{dumitru2025copyspec}, or lookahead \citep{fu2024lookahead}. Aggressive decoding verifies the input sentence in parallel and resumes copying at a unique match anywhere in the input, under greedy decoding \citep{sun2021instantaneous}; n-gram lookup and PLD+ \citep{somasundaram2025pld} and SAM Decoding \citep{hu2025sam} choose a match anywhere in the text at every step. The Splice Decoder re-aligns only at or after its cursor, preserves the output distribution under sampling, and shares its first pass across a group (Figure~\ref{fig:matrix}). Copy mechanisms \citep{gu2016copying,see2017get} and edit-based generation \citep{malmi2019encode,stahlberg2020seq2edits,gu2019levenshtein} change the model or its training, whereas the Splice Decoder works with any autoregressive model.

\paragraph{Between the two: speculation for RL rollouts.} Several systems speed up rollout generation by drafting from earlier rollouts of the same prompt \citep{he2026rhymerl,shao2026das}, from partial responses generated in idle periods \citep{xu2026bubblespec}, from other rollouts of the group \citep{qin2026seer}, or from drafters trained to track the policy \citep{hu2026tlt,zhang2026fastgrpo,chen2026respec}, and multi-sample speculative decoding drafts from parallel samples at inference time \citep{li2025multisample}; ReSpec argues that accepted multi-token drafts can shift the distribution of completed rollouts \citep{chen2026respec}, which Proposition~\ref{prop:exact} rules out for the Splice Decoder. None drafts from the task input, and we found none that shares the verification of a common draft across a group: prefix sharing reuses the prompt's KV cache or attention \citep{kwon2023vllm,zheng2024sglang,athiwaratkun2024bifurcated}, and tree-structured rollouts share sampled prefixes, so rollouts are no longer independent \citep{li2026treepo,hou2025treerl}.

\paragraph{Training: editors trained for edits.} NextCoder trains editors with SFT \citep{aggarwal2025nextcoder}. SWE-RL trains with GRPO \citep{shao2024deepseekmath} on a patch-similarity reward that needs no tests \citep{wei2025swerl}; we adapt its similarity term. PRepair's edit-aware reward penalizes over-editing on outputs that pass tests; smaller edits raise prompt-lookup acceptance, but the decoder is unchanged \citep{ke2026prepair}. These methods train for a decoder they take as given; Splice Training trains on the Splice Decoder's rollouts, for that decoder (Figure~\ref{fig:matrix}). SWE-agent shows that the editing interface changes resolve rates \citep{yang2024sweagent}, and SWE-Edit delegates edits to an editor subagent \citep{zhang2026sweedit}; the Splice Editor is such an editor, served as one tool.

\section{Conclusion}

We presented \ours{}, which treats an edit as two jobs, changing what was asked and reproducing the rest of the file exactly, and gives the second job to the source file at both inference and training time. The two halves reinforce each other. The Splice Decoder makes copying cheap without changing what the model would write, so the same decoder can serve an agent and generate the rollouts that train the editor. Splice Training, in turn, trains the editor to change only what was asked and to finish its rewrite, which is exactly the behavior the decoder rewards with speed. Together they let a whole-file rewrite pay mainly for the edit rather than for the length of the file, and they make a small trained editor a practical tool for a coding agent, which keeps its resolve rate and finishes its tasks sooner than with the untrained editor.

More broadly, whenever a model's output mostly repeats its input, decoding cost is not fixed at deployment: it is a joint property of the decoder and the policy, and both can be designed around the input.

\bibliographystyle{icml2026}
\bibliography{refs-claude}

\appendix
\onecolumn

\section{Proofs}
\label{app:proofs}

\paragraph{One-hot speculative sampling.} For a draft token $\delta$ fixed before the random numbers of position $t$ are drawn, Eq.~\ref{eq:accept} gives
\begin{equation*}
\begin{split}
\Pr[y_t = v] &= p_t(\delta)\,\mathbf{1}[v = \delta]\\
&\quad + \bigl(1 - p_t(\delta)\bigr)\frac{p_t(v)\,\mathbf{1}[v \neq \delta]}{1 - p_t(\delta)} = p_t(v).
\end{split}
\end{equation*}

\paragraph{Coupled implementation.} An equivalent implementation fixes the randomness in advance: it takes the Gumbel-max sample with noise keyed by the request's seed and by $t$, and accepts a draft token if and only if it equals that sample, the single-draft case of the coupling that \citet{rowan2025listlevel} extend to several drafts. Any exact drafter then writes the same tokens as standard sampling with the same seed, which makes timing comparisons token-paired.

\paragraph{Proposition~\ref{prop:exact}.} Order all token decisions of the $G$ samples by engine step, and within a step by sample and position. Follow one decision, the token at position $t$ of sample $r$, in four steps.
\begin{enumerate}[leftmargin=*,itemsep=1pt,topsep=2pt]
\item \emph{The draft is fixed first.} Everything decided earlier, in any sample, fixes $r$'s prefix $y^{(r)}_{<t}$ and its draft token for $t$, if any: a copy draft depends on the source and $y^{(r)}_{<t}$, an n-gram draft on $y^{(r)}_{<t}$, and a sibling draft on another sample's text from earlier steps.
\item \emph{The randomness is fresh.} The random numbers for this decision are drawn independently of all of that (under coupling, each sample's noise is keyed by its own seed).
\item \emph{Each token follows the model.} By the one-hot identity above, $\Pr[y^{(r)}_t = v \mid \text{earlier decisions}] = p(v \mid c, y^{(r)}_{<t})$; with no draft, the one-token step samples $p_t$ directly. Positions after a rejection are decided by a fresh pass on the corrected prefix, so this holds at every position.
\item \emph{Multiply.} Multiplying the conditional laws over the order gives
\begin{equation*}
\Pr[y^{(1)}, \dots, y^{(G)}] = \prod_r \prod_t p(y^{(r)}_t \mid c, y^{(r)}_{<t}) = \prod_r p(y^{(r)} \mid c).
\end{equation*}
so each sample has law $p(y^{(r)} \mid c)$, and the samples are independent.
\end{enumerate}
\emph{The first pass} is the special case of positions $1, \dots, L_r + 1$ with the uniforms $\xi^{(r)}$: position $i$ is accepted if and only if $\xi^{(r)}_i < q_i$, and the first rejection is followed by a draw from the residual. The probability recorded for $z_r$ under the residual is
\begin{equation*}
p(z_r \mid c, x_{1:L_r}) \,/\, (1 - q_{L_r+1}),
\end{equation*}
and adding $\log(1 - q_{L_r+1})$ recovers the policy's log-probability. The same correction applies to a token drawn from a residual after any later rejection; an engine that records $\log p_t$ of each output token, rather than the log-probability under the distribution it sampled from, needs none.
\emph{Greedy and coupled decoding.} For greedy decoding, the accepted prefix consists of argmax tokens and the token at the first mismatch is the argmax, so each output is the greedy sequence. Under coupling, the token at $t$ is the keyed Gumbel-max sample whatever the draft, which is distributed as $p_t$.

\paragraph{Proposition~\ref{prop:cost}.} Every forward pass of a sample commits at least one output token (the accepted prefix plus one sampled token), so there are at most $n'$ passes. If edit $e$ re-aligns exactly $k_0$ tokens after its last new token, it is decoded in $m_e + k_0$ one-token steps, the first of which is the token $z$ from the preceding copy step, which gives $m_e + k_0 - 1$ edit passes; adding the $V$ copy steps gives $S$. Each pass commits at most one token that is not an accepted draft token, whether the draft came from the source or from inside an edit, so $S \ge (1-\rho)\,n'$.

\paragraph{Numerical precision.} Proposition~\ref{prop:exact} holds in exact arithmetic. An implementation keeps it only if a wide verification pass and a one-token step compute the same probabilities, which floating-point arithmetic does not guarantee: bf16 rounding can break near-ties \citep{yuan2025nondeterminism}. In fp32, our Hugging Face implementation matched standard decoding token for token in all 1,260 runs (\S\ref{sec:res-offshelf}). In vLLM with batch-invariant kernels, the Splice Decoder and n-gram+ wrote identical text on all 64 paired draws (eight files, eight draws each).

\section{Copying from sibling outputs}
\label{app:siblings}
vLLM has two model runners. Table~\ref{tab:buildup} uses the newer one, V2, without sibling drafts. This experiment uses the older one, V1, on which our drafter can also propose text that another output of the group has already written; each receiving output verifies the proposed tokens against its own history.

\begin{table}[H]
\centering\small
\caption{\textbf{Sibling drafts save 2.1\% of rollout time on vLLM's V1 runner.} Letting a rollout draft from what its siblings already wrote cut the time of four rollout rounds from 211.79 to 207.32 s, with the same accuracy (211/512 outputs matched the reference syntax tree either way). Eight rollouts per prompt; shared first pass off.}
\label{tab:v1siblings}
\begin{tabular}{lrr}\toprule
Sibling proposals & Total time & Reference AST matches \\
\midrule
Off & 211.79 s & 211/512 \\
On & 207.32 s & 211/512 \\
\bottomrule\end{tabular}
\end{table}

\section{Timing workloads}
\label{app:timing}

\paragraph{Prompt sets.} The rollouts of Table~\ref{tab:buildup} are GRPO steps of Splice Training at $T = 1$. They were held out from tuning the decoder and the n-gram drafter. The single requests are typical requests from these rounds, the most repetitive files of the held-out repositories, and constructed repetitive files. The file types of Table~\ref{tab:fresh} come from edits outside the training data: real commits to files with little or much repeated code, and synthetic registries in which each edit changes one number.

\paragraph{Measurement.} Timings use vLLM with its standard kernels. Single-request speedups use the fastest of three Splice Decoder timings; the first timing alone gives similar speedups (19.4\x{} and 31.4\x{}). The timer of the shared first pass leaves out some host work. Over n-gram+, the rollout speedup has a 95\% interval of 0.997 to 1.52 over four rounds, and every single-request interval is at or above 1. These comparisons are geometric means over rounds or requests, so they differ slightly from ratios of Table~\ref{tab:buildup}'s columns.

\section{RL evaluation details}
\label{app:rl-eval}

\paragraph{Evaluation.} We evaluate the Splice Training checkpoint chosen on validation. Held-out repositories and PR-Edit are scored by AST equality with the reference edit, and CanItEdit by its hidden tests, on 208 of its 210 items (one problem fails our calibration check). Pass@1 averages several samples per prompt.

\paragraph{Training.} GRPO runs from the SFT start (LoRA rank 32) with eight rollouts per request at $T = 1$, sixteen requests per step and advantages scaled over the batch. The request pool is re-screened every 64 steps; at the start it mixes 3,868 requests the SFT start sometimes solves with 4,324 it never solves, and up to four of the sixteen requests in a step carry a hint.

\paragraph{What each stage changes.} Fine-tuning teaches the task: on planner-style validation requests, the share of rewrites with an unrequested change falls from 65\% for the untrained model to 24\%. It leaves room for learning from the editor's own rewrites: at $T = 1$, the SFT start solves 52\% of held-out edits within sixteen samples but 29\% with one. And exactness matters for the reward: when we rescored rollout groups from an earlier run that mixed right and wrong rewrites, a similarity-based reward gave 19--23\% of its positive advantage to wrong rewrites, and Eq.~\ref{eq:reward} gave 2--4\%.

\paragraph{Accuracy.} Under greedy decoding, held-out accuracy rises from 16.0\% for the untrained model to 38.3\% for the SFT start and 41.3\% for Splice Training; matched SFT reaches 42.4\%. Every gain of Splice Training over its SFT start in Table~\ref{tab:policy} has a paired 95\% interval above zero. Against matched SFT, it leads on both outside benchmarks (on CanItEdit, 17 items against 5 that only one of the two solves; McNemar $p = 0.017$) and loses less accuracy as the temperature rises.

\paragraph{Decoding cost.} At $T = 1$, Splice Training commits 1.58\x{} as many tokens per pass as its SFT start (95\% interval 1.45--1.73). The gain holds without the prompts on which any editor reached its length limit (1.29\x{}, 1.23--1.35), and on CanItEdit.

\paragraph{The tail.} The greedy runs of Figure~\ref{fig:decodetail} cover 1,571 prompts: 600 of the 737 held-out edits (all but a set of 137 large edits), each under two or three instruction styles. Splice Training's outputs reach the length limit on 5 of them, against 21 for its SFT start and 25 for matched SFT. Each runaway runs to the limit, so these few outputs, under 2\% of the total, take about a quarter of the SFT models' passes.

\end{document}